\documentclass[conference]{IEEEtran}

\usepackage[T1]{fontenc}
\usepackage{amsmath,amssymb,array,graphicx}
\usepackage[hidelinks,pdfencoding=auto]{hyperref}
\newtheorem{theorem}{Theorem}
\newcommand{\bin}{\{0,1\}}
\newcommand{\ind}{\mathbf{1}}
\newcommand{\R}{\mathbb{R}}
\newcommand{\fr}[1]{\left\lfloor #1 \right\rfloor}
\hypersetup{
  pdftitle={Decision Certificates Without a Shared Snapshot: Budgeted Evidence Planning for Tool-Using Agents},
  pdfauthor={K. Bhargavi and Muralidhar Kurni},
  pdfkeywords={AI planning, partial observability, tool-using agents, decision certificates, aggregate queries}
}

\begin{document}

\title{Decision Certificates Without a Shared Snapshot\\
Budgeted Evidence Planning for Tool-Using Agents}

\author{
\IEEEauthorblockN{K. Bhargavi and \href{https://orcid.org/0000-0002-3324-893X}{Muralidhar Kurni}}
\IEEEauthorblockA{Anantha Lakshmi Institute of Technology \& Sciences, India\\
\href{mailto:bhargavikonakanti@gmail.com}{bhargavikonakanti@gmail.com}\quad
\href{mailto:muralidhar.kurni@gmail.com}{muralidhar.kurni@gmail.com}}
}

\maketitle

\begin{abstract}
Tool-using agents often face a decision after reading independent systems at different times. When those systems expose only aggregates, the agent must decide which additional counts to request and when the available evidence cannot justify a verdict. We introduce a certificate for threshold rules over a matched roster and an evidence planner with a fixed observation budget. Two local revision fences bound the observation window at each source. A dynamic program computes the strongest bounds the verifier could obtain by refining selected group counts optimistically. If even those bounds cannot settle the threshold, the agent can abstain without losing a verdict the interval verifier could issue within budget. Across 6,435 procurement and county replay scenarios, adding this stopping rule to a greedy observation policy preserved its verdict on every task. At a budget of four, the rule reduced additional group requests by 26.8\% in procurement and 37.9\% in the county replay. Every issued verdict agreed with the reference. Controlled PostgreSQL and SQLite fixtures demonstrate independent checks of two decisions using only the source-wide and requested group receipts. We release the planner, replay fixtures, and verifiers.
\end{abstract}


\section{Introduction}
Consider a procurement agent that must report whether a queue needs review. An invoice service and a goods receipt service maintain the flags involved in the rule. The agent can count matches in its cached records, but the reads may refer to different versions and yield the wrong verdict. Some services offer counts after the initial read and withhold updated row values. The agent then faces a planning problem under partial observability. It must establish one of two outcomes at a declared boundary, select further observations when the existing evidence is inconclusive, and stop when its available tools cannot settle the question.

Two gaps matter in this setting. With observations spanning the original reads through the closing revisions, the cached verdict always remains possible when the sources can jointly retain their cached flags. This can prevent a sound verifier from correcting a known stale decision. With independent count summaries, the useful group of entities to inspect can also vary across decisions. Asking for the largest group or consulting a source with many recent changes can spend a request on a statistic that leaves both outcomes possible.

We separate the cached reference from the observation window using two local revision fences. Sources publish population-wide summaries and optionally answer counts for registered groups defined by the cached flags. The agent represents what it knows as intervals over group and source counts. It plans directly against whether those intervals could certify either verdict after further observations. A polynomial-time reachability calculation gives a sound reason to stop even before making the remaining calls. The verifier and the observation policy run on structured inputs. A language model can invoke them as tools without supplying their evidence or making the final certification decision.

Our contributions are as follows.
\begin{itemize}
 \item We give an evidence planning method for threshold decisions over independent sources. It tests whether either verdict is reachable within the remaining request budget in the marginal-interval model under optimistic replies. A negative result justifies stopping at any step of a contingent sensing policy.
 \item We derive an integer dynamic program for that test by combining sharp finite-population bounds with a budget allocation across groups. We also identify when temporal evidence can rule out a stale verdict and give a checker for the registered observation boundary.
 \item We evaluate six sequential sensing policies and a hindsight ceiling over 6,435 scenarios derived from two public workloads. We check the planner against exhaustive search and verify selective evidence transcripts generated from controlled PostgreSQL and SQLite histories.
\end{itemize}

The evaluation treats source access as an experimental condition. County histories come from three public reporting products, and the procurement sources are separate projections of one event log. The agent receives the same initial evidence and has the same menu of group requests in each comparison. Only the evaluator can inspect the aligned reference state.

\section{Model and Observation Boundary}
The model isolates a fixed roster from the records and timing that may change during a workflow. Its first two assumptions are common entity keys and a consistent local read from each source.

\subsection{Roster, rule, and evidence}
Let \(R\) be a roster of \(n\) entities and let there be \(m\) sources. Source \(i\) holds a Boolean flag \(X_{ri}\) for each \(r\in R\). A source can compute the flag locally from a registered predicate. Let \(q_{ri}\) be the flag observed for entity \(r\) in source \(i\)'s initial snapshot. We call the stored observation an \emph{anchor}. Row \(q_r=(q_{r1},\ldots,q_{rm})\) combines caches from separate sources and serves as a reference pattern.

The workflow registers a rule \(g:\bin^m\rightarrow\bin\) and a threshold \(\tau\in\{1,\ldots,n\}\). At the desired boundary \(c\), it asks whether
\begin{equation}
 F_g(X(c))=\sum_{r\in R}g(X_r(c)) \ \ge\ \tau.
 \label{eq:query}
\end{equation}
The rule may be monotone, such as an intersection, or nonmonotone, such as masked disagreement. This study assumes a complete Boolean anchor per source and a roster fixed for the duration of the query. Schema changes, joins on ambiguous identifiers, and rows that enter or leave the population require a new registration or a wider model.

\subsection{Bracketing the observation}
\label{sec:visibility}
\begin{figure*}[!t]
 \centering
 \includegraphics[width=\textwidth]{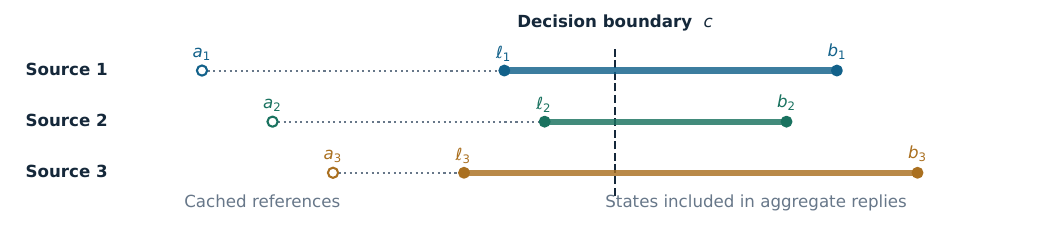}
 \caption{Three histories bracket the coordinator's decision. The cached anchors precede the left fences. Each source returns an aggregate over its own fenced interval. The horizontal spacing is schematic.}
 \label{fig:boundary}
\end{figure*}

Figure~\ref{fig:boundary} distinguishes the cached read from the revisions used to certify a decision. Source \(i\) provides an anchor at its local revision \(a_i\). Before marking \(c\), the coordinator requests a left fence \(\ell_i\) and waits for an acknowledgment from every source. After marking \(c\), it issues the closing requests. Each source obtains its right fence \(b_i\) after receiving its closing request. The order of these events gives \(a_i\preceq\ell_i\preceq c\preceq b_i\) without a common clock. The read and the fences can refer to the same revision if a source is quiet.

Each response binds the decision identifier and fence revisions to a registration covering the source generation, roster, anchor, rule, threshold, and group plan. The coordinator records left acknowledgments and right requests in one event order. The connector must summarize a set of states that contains the flag state visible to the registered read at \(c\). Enumerating the local revision sequence in \([\ell_i,b_i]\) suffices when each such visible state corresponds to a revision in that sequence. With other visibility semantics, the connector must construct a conservative set that still covers the state at \(c\). The event order establishes the bracket. Coverage of the visible state is a separate assumption about the connector. The verifier checks receipt compatibility, declared completeness, and ordering before checking the arithmetic.

\begin{theorem}[Limit of anchor-inclusive evidence]
\label{thm:anchorlimit}
If each source can take its complete cached column at the decision boundary under the released constraints, and the evidence imposes no cross-source restriction excluding their combination, the verifier cannot soundly certify a reversal of the cached verdict.
\end{theorem}
\begin{IEEEproof}
Set \(X(c)=q\). Every source constraint then holds by assumption. If a certificate contradicted the verdict for \(q\), it would be false for this compatible state. In particular, joint change hulls spanning \([a_i,b_i]\) contain the zero-change point for every scope, so the same construction satisfies all such whole-roster and regional hulls.
\end{IEEEproof}

\subsection{Local changes relative to the anchor}
For any scope \(G\subseteq R\) and source revision \(t\) in the window, define
\begin{align}
 U_{Gi}(t) &= \sum_{r\in G}\ind\{q_{ri}=0,\ X_{ri}(t)=1\},\\
 D_{Gi}(t) &= \sum_{r\in G}\ind\{q_{ri}=1,\ X_{ri}(t)=0\}.
 \label{eq:directions}
\end{align}
The current positive count equals the anchor count plus \(U_{Gi}-D_{Gi}\). The disagreement with the anchor equals \(U_{Gi}+D_{Gi}\). Tracking only separate extremes of these quantities retains fewer constraints than tracking their joint values. Using the same fixed roster, a source reports
\begin{equation}
 H_{Gi}=\operatorname{conv}\{(U_{Gi}(t),D_{Gi}(t)):t\in[\ell_i,b_i]\}.
 \label{eq:hull}
\end{equation}
Only vertices are needed for linear bounds. A projection that remains quiet throughout the fenced interval contributes one point, which can differ from \((0,0)\) after changes before the left fence. Whole-roster and group summaries share the same local reference and two fences.

\section{Decision Certificates}
The verifier decides whether every assignment compatible with the evidence puts the count on the same side of the threshold. For cardinality rules it can check source count intervals directly. The more general certificate uses joint change summaries and also handles nonmonotone rules.

\subsection{Sharp group bounds for cardinality rules}
For a rule requiring at least \(k\) of \(m\) flags, let \(G\) contain \(s\) rows. Source \(i\) supplies the minimum and maximum \(L_i,H_i\) of its positive count in \(G\) over its fenced interval. The partition is registered from the anchors. In our experiments, a group corresponds to an identical cached Boolean signature. Small signatures are pooled and the number of groups is capped. Sources receive the group membership for the common roster as part of registration. They return two integers per group.

For a vector of fixed marginals \(d=(d_1,\ldots,d_m)\), let \(d_{(1)}\ge\cdots\ge d_{(m)}\) be its sorted entries. Classical sharp bounds for sums of events use marginal probabilities \cite{ruger,rugerinterval}. We use the finite-roster form. The construction below shows that its integer endpoints are attained on the registered roster, with no additional rows. Define
\begin{equation}
 M_k(s,d)=
 \min\left\{s,\min_{0\le j<k}
 \fr{\frac{\sum_{i=j+1}^{m}d_{(i)}}{k-j}}\right\}.
 \label{eq:sharp}
\end{equation}

\begin{theorem}[Sharp bounds under interval marginals]
\label{thm:sharp}
Given the released count intervals in a group, the least and greatest possible numbers of matches are
\begin{equation}
 \left[s-M_{m-k+1}(s,s\boldsymbol 1-L),\ M_k(s,H)\right].
 \label{eq:sharp_interval}
\end{equation}
For disjoint groups with only their own interval constraints, the corresponding whole-roster endpoints are the sums of the group endpoints.
\end{theorem}
\begin{IEEEproof}
If \(z\) rows satisfy the rule, each must have at least \(k-j\) positives outside any \(j<k\) columns. Omitting the \(j\) largest gives the upper bounds in \eqref{eq:sharp}. To show attainment, set \(z=M_k(s,d)\). If \(z=0\), the upper bound already gives the claim. For \(z>0\), the definition implies \(\sum_i\min(d_i,z)\ge kz\). If at least \(k\) columns have \(d_i\ge z\), their contributions suffice. Otherwise, omit exactly the columns with \(d_i\ge z\) and use its bound in \eqref{eq:sharp}. Choose column degrees \(e_i\le\min(d_i,z)\) that sum to \(kz\). Lay down the \(e_i\) positions for each column in cyclic order over \(z\) rows, continuing cyclically between columns. No column visits a row twice, and each row receives exactly \(k\) entries. The remaining \(d_i-e_i\) ones fit in the free positions of their respective columns. This realizes at least \(z\) matches, and the upper bound prevents more. Monotonicity attains the maximum over interval marginals at \(H\). Complementing the flags and using the failure rule with threshold \(m-k+1\) gives the lower bound at \(L\). Disjoint groups can attain their endpoints independently.
\end{IEEEproof}

The interval is sharp relative to the released per-group constraints. Source-specific revision relationships and additional root summaries can impose further restrictions. Complementing selected columns before applying the rule only requires transforming their intervals. Computing \eqref{eq:sharp_interval} takes \(O(m\log m)\) per group by sorting and accumulating the tail sums. The check uses no optimizer.

The grouping matters even when there is no temporal uncertainty. With four rows, let a quiet column have two positives. Suppose the other column rises from zero in exactly one row. The whole-roster summaries allow a conjunction count of zero or one because they do not indicate where the rise falls. Grouping by the quiet column's cached bit and supplying a count for each group distinguishes the two cases. The sides of this example have the same whole-roster count and change statistics at the cut.

\section{Budgeted Evidence Planning}
An initial certificate gives the agent a belief state over possible decision-time counts. The agent can refine that belief by requesting selected observations. The terminal actions report that the threshold is met, report that it is below the threshold, or abstain. The budget limits the number of additional source-and-group count pairs requested for the same cut. A source can return several requested pairs in one transport message. We count each pair that is requested once.

\subsection{Beliefs and sensing actions}
Each source initially supplies whole-roster intervals for its positive count and its upward and downward changes. Let \(A_{Gi}\) be the cached positive count in group \(G\) at source \(i\), and \(A_i\) the source's cached positive count over all \(n\) rows. Group \(G\) has \(A_{Gi}\) cached ones and \(s_G-A_{Gi}\) cached zeros. The cached rows outside \(G\) can account for at most \(A_i-A_{Gi}\) falls and at most \((n-A_i)-(s_G-A_{Gi})\) rises. These capacities project the source-wide change intervals onto \(G\). Adding rises and subtracting falls gives an initial interval for the current positive count in \(G\). We also intersect it with the bounds implied by the total positive count and the outside-group capacity.

An observation \(a=(G,i)\) returns the minimum and maximum counts in \(G\) over the states covered by the source's two fences. The agent intersects the corresponding belief interval with the reply. It sums the group endpoints from \eqref{eq:sharp_interval} and intersects that interval with the rule-count interval computed from the whole-roster receipts. Before evaluating the threshold, the verifier rejects an empty intersection or a source whose grouped count range cannot overlap its whole-roster count interval. Each sensing action refines one count interval. Correlations across groups are left outside the planning model.

\subsection{Computing the best certificate within a budget}
For a positive certificate, the most favorable conceivable reply about column \(i\) changes the group lower marginal \(L_i\) to \(H_i\). For a negative certificate, the favorable reply changes \(H_i\) to \(L_i\). These are optimistic singletons permitted by the current marginal intervals. They need not be the counts that the sources can actually return. It follows from monotonicity that, for any subset of newly queried cells, these hypothetical updates dominate all actual updates in the respective directions.

For a negative certificate, define \(d_i=H_i\), \(\widehat d_i=L_i\), and \(h=k\). The objective is to minimize \(M_h(s_G,d)\). For a positive certificate, define \(d_i=s_G-L_i\), \(\widehat d_i=s_G-H_i\), and \(h=m-k+1\). The objective is to minimize the maximum number of failed rows in \eqref{eq:sharp_interval}. Both cases reduce to choosing at most \(b\) available columns whose counts can decrease from \(d_i\) to \(\widehat d_i\) in the corresponding bound.

Equation~\eqref{eq:sharp} writes the best upper bound as the minimum of \(s_G\) and a family of tail sums divided by \(h-j\). For a chosen \(j<h\), minimizing the bound amounts to omitting \(j\) columns and minimizing the sum of the remaining counts after at most \(b\) refinements. The two minimizations can be exchanged. A query to an omitted column has zero effect on that tail sum and can be dropped from its witness.

Let \(D_t(j,b)\) be the minimum remaining-column sum after processing the first \(t\) columns, using exactly \(j\) omissions and \(b\) refinements. The state \(D_0(0,0)\) is zero and other initial states are \(+\infty\). For column \(t\), the recurrence is
\begin{equation}
 \begin{split}
 D_t(j,b)=\min\{&
 D_{t-1}(j,b)+d_t,\ D_{t-1}(j-1,b),\\
 &D_{t-1}(j,b-1)+\widehat d_t\}.
 \end{split}
 \label{eq:tail_dp}
\end{equation}
The final term is available only for a permitted unqueried cell. Minimizing \(\lfloor D_m(j,r)/(h-j)\rfloor\) over \(0\le j<h\) and \(0\le r\le b\), and capping the result at \(s_G\), yields the best optimistic score for that group and budget. Recording choices recovers the cells attaining it. An outer budget allocation adds group endpoints for either verdict. It maximizes the lower endpoint for \emph{at or above} and minimizes the upper endpoint for \emph{below}. For \(p\) disjoint groups, both calculations take \(O(pm^2 B+pB^2)\) arithmetic operations for a positive budget \(B\), using backpointers for witness reconstruction. The calculation avoids enumerating subsets of source cells.

\begin{theorem}[Stopping under a request budget]
\label{thm:budget}
Suppose the current interval crosses the threshold. If the best optimistic lower endpoint remains below \(\tau\) and the best optimistic upper endpoint remains at or above it, no sequence of permitted requests of total cost at most \(B\) can certify either verdict using the stated interval verifier.
\end{theorem}
\begin{IEEEproof}
Fix any terminal history of a sensing policy with at most \(B\) observations. Let \(S\) be the cells queried along that history. The returned lower marginals are at most the optimistic lower marginals for \(S\), and the returned upper marginals are at least the optimistic upper marginals for \(S\). By monotonicity, the actual lower endpoint is at most the optimistic lower endpoint for \(S\), and the actual upper endpoint is at least the corresponding optimistic upper endpoint. Equation~\eqref{eq:tail_dp} and the allocation across groups consider each permitted subset of that size through the minimizing tail sums. A whole-roster interval that already crosses \(\tau\) cannot change which side is certified by intersection. Hence every affordable terminal history remains unresolved under the verifier. Independently setting the selected counts to their favorable endpoints attains the optimistic result in the relaxed interval model. Additional constraints on realizable replies can make some optimistic histories infeasible.
\end{IEEEproof}

As a small example, take three groups of five rows and a conjunction of two flags. One source has three positive flags per group. The other source's count may be zero to five in each group. A request gives the latter count's interval for one group. At threshold five, one request can raise the best lower bound only to three or reduce the best upper bound only to six. The agent can terminate immediately with a one-request budget. With two requests, some possible replies suffice. The outcome remains contingent on which counts the sources report.

\subsection{Observation order}
Reachability pruning can precede any selection rule. With a fixed reply at each cell and identical tie-breaking, pruning follows the same observation sequence until it certifies or stops. Theorem~\ref{thm:budget} ensures the truncated suffix could not have certified a verdict within the budget.

Our main policy chooses the observation with the largest ratio of possible one-step improvement to the remaining distance to a certificate. It computes that ratio for both verdicts and replans after the reply. A separate policy follows a shortest optimistic witness, a set of requests that could suffice under favorable replies. It forecasts group counts by distributing the midpoint of source-wide changes over eligible cached flags. The forecast ranks the first observation within a witness and across equally short witnesses for opposite verdicts. The reachability calculation and verdict checker use integer evidence.

\section{General Boolean Certificates}
The budgeted planner uses disjoint marginal intervals for cardinality rules. More general Boolean rules and overlapping scopes can use the following certificate. We use this method as a comparator with the same temporal evidence.

\subsection{Certificate inequality}
Let \(\mathcal G\) be the registered family of scopes. Define
\[
 z(q,y)=
 \big((1-q_i)y_i,\ q_i(1-y_i)\big)_{i=1}^{m}
\]
for two Boolean rows \(q,y\). Write \(z_i(q,y)\) for the pair belonging to column \(i\). Let \(w_{Gi}\in\R^2\) be a multiplier for each released scope and source. The support function of \(H\) is
\[
 h_H(w)=\max_{x\in H}w^\top x.
\]
For a row \(r\), its residual under the multipliers is
\begin{equation}
 \rho_g(r,w)=
 \max_{y\in\bin^m}
 \left[g(y)-\sum_{\substack{G\in\mathcal G\\r\in G}}
           \sum_{i=1}^{m} w_{Gi}^{\top}z_i(q_r,y)\right].
 \label{eq:residual}
\end{equation}
Then define the real-valued bound
\begin{equation}
 B_g(w)=\sum_{r\in R}\rho_g(r,w)
          +\sum_{G\in\mathcal G}\sum_{i=1}^{m}h_{H_{Gi}}(w_{Gi}).
 \label{eq:bound}
\end{equation}
Rows with the same cached pattern and scope membership have the same residual. The checker can evaluate that maximum once per group and multiply by its size.

\begin{theorem}[Soundness at the boundary]
\label{thm:sound}
For any multipliers \(w\) and any state at \(c\) meeting the registered source contract, \(F_g(X(c))\le \lfloor B_g(w)\rfloor\). With multipliers \(w^+\) for \(g\) and \(w^-\) for \(1-g\), the valid integer interval is
\begin{equation}
 \left[
 n-\min\{n,\fr{B_{1-g}(w^-)}\},
 \ \min\{n,\fr{B_g(w^+)}\}
 \right].
 \label{eq:interval}
\end{equation}
\end{theorem}

\begin{IEEEproof}
For each row, substitute \(X_r(c)\) into the maximum in \eqref{eq:residual} and rearrange. Summing the weighted terms over rows gives
\(\sum_{G,i}w_{Gi}^{\top}(U_{Gi}(c),D_{Gi}(c))\).
By bracketing, each pair is an element of \(H_{Gi}\), so its contribution is at most \(h_{H_{Gi}}(w_{Gi})\). This proves the real upper bound. The count is an integer, so flooring preserves validity. Applying the same argument to \(1-g\) and using \(F_{1-g}=n-F_g\) proves the lower endpoint.
\end{IEEEproof}

For \([L,U]\) in \eqref{eq:interval}, the verifier certifies \emph{at or above} when \(L\ge\tau\) and \emph{below} when \(U<\tau\). It reports \emph{undetermined} otherwise. Overlapping scopes are valid in \eqref{eq:bound}. A row contributes to every scope to which it belongs, and the residual subtracts exactly those contributions.

\subsection{Finding multipliers and checking them}
For fixed evidence the residual maxima and support maxima are convex piecewise-linear functions of \(w\). To minimize \(B_g\), introduce a variable \(\alpha_p\) for each row group \(p\) and \(\beta_{Gi}\) for each support maximum. The notation \(G\ni p\) means that all rows in group \(p\) belong to \(G\). Impose
\begin{align}
 \alpha_p+\sum_{G\ni p}\sum_i w_{Gi}^{\top}z_i(q_p,y)
   &\ \ge\ g(y)\quad(y\in\bin^m),\\
 \beta_{Gi} &\ \ge\ w_{Gi}^{\top}x\quad(x\in\mathrm{vert}(H_{Gi})).
\end{align}
The objective is \(\sum_p n_p\alpha_p+\sum_{G,i}\beta_{Gi}\), where \(n_p\) is the group size. The calculation for \(1-g\) uses the same constraints with its own objective scores. The dual view assigns nonnegative mass from each cached pattern to possible final Boolean patterns and constrains the resulting change totals to the declared hulls. Its masses may be fractional. The optimal bound is therefore exact for this linear relaxation under feasibility and boundedness. Integrality or synchronized histories could shrink the set of possible states further.

Our optimizer returns coefficient numerators over a shared denominator. The independent checker substitutes these rational values, reevaluates each residual and support, and rounds down only after the sum. Doubling polygon coordinates also permits baseline polygons with half-integer vertices to be checked with integer arithmetic. Multipliers rounded by the optimizer need no feasibility repair because every vector gives a sound inequality; rounding can affect how tight the result is. The certificate excludes the optimizer's internal status and floating-point objective.

With \(P\) row groups and \(V\) reported vertices across all scope and source pairs, there are \(P2^m+V\) linear inequalities for each solve. The implementation targets small \(m\). A workflow with a larger number of flags can use a rule with an efficient residual maximization or accept the cost of enumerating possible row patterns. The source-side construction scales with local changes and the observed roster.

\subsection{Refinement and narrower replies}
A coordinator can begin with the whole roster and ask for summaries on predeclared strata when the interval remains inconclusive. The solver then assigns multipliers for the whole roster and for each released stratum. Setting newly introduced weights to zero recovers the previous objective. Retaining the previous checked interval and intersecting it with a refined interval prevents a weaker numerical witness from losing an earlier decision.

A second option sends a small number of coefficients to a source and receives only the corresponding support values. For the two interval endpoints, a source can return one maximum for each supplied pair of coefficients. The checker can verify the residual arithmetic exactly while trusting the source's reported maxima under the same anchor and fence contract. This option trades a smaller reply for the need to select coefficients before seeing the full shape. The replay tests a single round using coefficients fitted to directional extrema.

\section{Evaluation of Agent Evidence Planning}
We replay the sensing policies on the same registered decisions and source windows. Each policy receives cached flags, source-wide aggregates, and a budget. A tool adapter supplies only the requested group interval. The aligned reference count is kept in the scoring process.

\subsection{Tasks, baselines, and outcomes}
The county replay covers 665 counties with temperature, air quality, and drought flags. The agent decides whether a registered number of counties meet a rule requiring two or three flags. County thresholds include fixed fractions of the roster and values near the cached count. The procurement replay uses 223,019 line items projected into goods receipt and invoice sources. The agent asks whether enough items have both receipts or whether enough items have an invoice with no positive goods receipt balance. The second rule complements the goods column before applying the conjunction. All procurement thresholds are offsets from the cached count. Sections~\ref{sec:initial_experiments} and \ref{sec:fences} describe the workloads and windows.

We compare fixed group-and-source order, largest interval width, and greedy certificate gain. The proposed policy applies budgeted pruning before choosing the same greedy action. An unrestricted pruning baseline uses the same observations and execution budget, but its stopping test allows every remaining interval to be refined. We also test observation order based on the shortest optimistic witness. All policies share the same initial evidence, request menu, and verdict checker. We report resolutions, corrections to stale verdicts, and additional group requests for budgets of zero, one, two, four, and eight. The mandatory source-wide replies are common to all policies and excluded from the request count. The hindsight ceiling computes the best affordable subset once all potential replies are known. The experiment uses scripted sensing policies and deterministic scoring.

\subsection{Request savings and remaining ambiguity}
Table~\ref{tab:planning} compares the policies with four additional group requests allowed per task. The pruning test preserves the greedy policy's verdict on every task at each tested budget. At four requests, it cuts additional requests by \(37.9\%\) in the county replay and \(26.8\%\) in procurement. The reduction applies to requested count pairs. A deployment can batch those requests, and latency and transport overhead depend on the adapters.

\begin{table}[!t]
 \centering
 \caption{Agent decisions and total additional requests at a budget of four per task. The hindsight ceiling uses advance knowledge of every permitted reply and has no request tally.}
 \label{tab:planning}
 \setlength{\tabcolsep}{3pt}
 \begin{tabular}{@{}lrrrr@{}}
 \hline
 & \multicolumn{2}{c}{County} & \multicolumn{2}{c@{}}{Procurement}\\
 Policy & Decided & Requests & Decided & Requests\\
 \hline
 Fixed order & 808 & 14,633 & 1,416 & 4,287\\
 Largest width & 869 & 14,562 & 1,691 & 3,364\\
 Greedy gain & 1,327 & 13,651 & 1,695 & 2,501\\
 Greedy, unrestricted pruning & 1,327 & 13,544 & 1,695 & 1,852\\
 Greedy, budgeted pruning & \textbf{1,327} & \textbf{8,481} & \textbf{1,695} & \textbf{1,831}\\
 Witness order & 1,294 & 9,108 & 1,693 & 1,827\\
 Hindsight ceiling & 1,583 & \textemdash & 1,695 & \textemdash\\
 \hline
 \end{tabular}
\end{table}

At a budget of four, the budgeted check saves 5,063 more requests on county tasks than the unrestricted check and 21 more on procurement. On procurement at a budget of one, it saves 157 more requests. At a budget of eight, both checks use 1,856 requests in procurement. The gains from accounting for the remaining budget depend on the workload and the budget.

\begin{figure*}[!t]
 \centering
 \includegraphics[width=\textwidth]{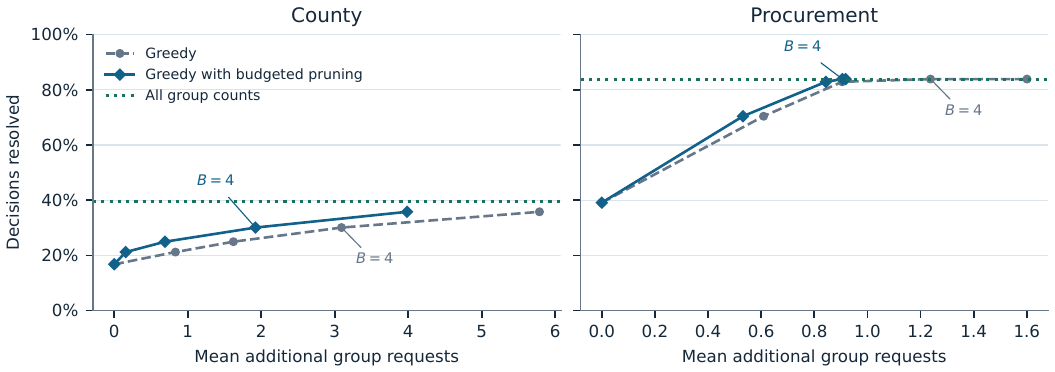}
 \caption{Decision coverage versus mean additional group requests. Points correspond to budgets of zero, one, two, four, and eight, with \(B=4\) marked on each curve. The panels have separate horizontal scales. Greedy with budgeted pruning returns the same verdicts as greedy at each budget. The dotted line gives coverage with all permitted group counts.}
 \label{fig:planning}
\end{figure*}

Figure~\ref{fig:planning} shows coverage and mean request count across budgets. Procurement reaches its aggregate-evidence ceiling of 1,695 resolutions at four requests, including 454 corrections. The county method with budgeted pruning resolves 1,327 at that budget, compared with 1,583 under hindsight and 1,749 with all group counts. Of the 1,654 county scenarios near the cached threshold, it settles 57. The hindsight ceiling there is 100, and all group counts settle 131. In procurement, it settles 1,044 of 1,320 near-anchor cases. The witness-based order reaches slightly fewer decisions at this budget on both workloads because an optimistic witness can favor groups whose observed intervals are less informative.

Every issued verdict agrees with the aligned reference. The 6,435 scenarios cover 6,405 distinct window--rule--threshold combinations. Thirty county cases occur in both threshold families. Giving each distinct county case equal weight at a budget of four retains 1,327 decisions and reduces the greedy request totals from 13,531 to 8,405, a \(37.9\%\) reduction. Scenarios with the same window share the same source histories.

\subsection{Conformance and computational scale}
We checked the reachability calculation on 21,213 finite interval instances and 71,667 corresponding budget levels. Exhaustive search enumerated each affordable subset and every possible exact reply for the refined cells. Both optimistic endpoints agreed, and every dynamic-programming witness attained its reported endpoint. In a separate CPU experiment on one 100-row group with a budget of four, the dynamic program and exhaustive subset enumeration agreed through 16 source flags. The medians at 16 flags were approximately \(0.53\) and \(64.79\) ms, respectively, across seven input instances. At 64 flags the dynamic program took a median of \(9.05\) ms. These timings cover in-process planning.

\section{Separation and Implementation}
We first isolate a case in which keeping the coordinates together changes a decision. We then describe how a database can maintain the two counts from committed updates.

\subsection{Two histories with identical separate extrema}
Consider a five-entity roster. Source \(A\)'s anchor has three zeros and two ones. A quiet source \(B\) holds that same original pattern. A quiet mask \(M\) selects two of the three zero rows and both one rows. The rule is \(M\land(A\ne B)\). Its count is the number of changes in the four selected rows. The possible directional points in the two local windows are
\begin{align*}
 S_1&=\{(0,0),(3,0),(3,1),(1,1),(0,2)\},\\
 S_2&=(S_1\setminus\{(1,1)\})\cup\{(2,2)\}.
\end{align*}
Both windows have maximum rise 3, maximum fall 2, maximum disagreement 4, and positive count range \(0\) to \(5\). Each point can arise by updating a suitable set of rows relative to the same anchor. Both histories can use the same number of revisions and the same final directional point \((0,2)\).

\begin{figure}[!t]
 \centering
 \includegraphics[width=\columnwidth]{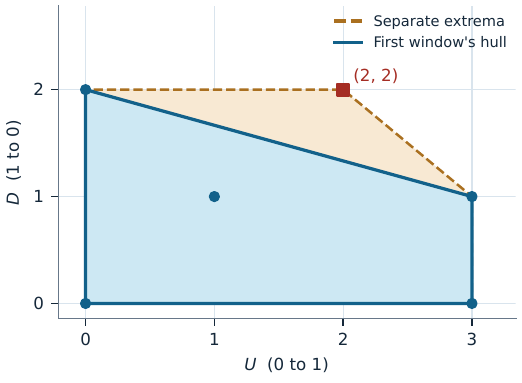}
 \caption{Joint changes in the five-row construction. The broad polygon is compatible with the separate count, disagreement, and directional extrema. The first history lies in the blue hull. Adding $(2,2)$ while replacing the interior point $(1,1)$ gives a second history with identical extrema in which four selected rows can change.}
 \label{fig:separation}
\end{figure}

Figure~\ref{fig:separation} plots the first history and the common directional bounds. The first hull implies \(U+3D\le 6\). To reach four selected changes, at least two selected zeros must rise and two selected ones must fall, which would require \(U+3D\ge 8\). The checked interval for the first history is \([0,3]\). The second history can reach four at \((2,2)\) by changing exactly the selected rows. A verifier that sees only the extrema shared by the two histories cannot certify \emph{below four} for the first history while remaining sound for the second. This is a separation in the available evidence and applies irrespective of how a verifier reasons about the unchanged extrema.

\subsection{Summaries from change journals}
With a fixed roster and known anchor bits, the source stores the current bit for each tracked row. For a committed update with old and new bits \(o,e\), an anchor-zero row contributes \(e-o\) to \(U\), and an anchor-one row contributes \(o-e\) to \(D\). After processing the entire transaction, the source records the current pair. Multiple writes to one row in the same transaction affect the resulting pair only through their final visible state. Aborted writes do not contribute. Sorting the distinct committed pairs and computing a planar hull gives the vertices in \eqref{eq:hull}. For \(J\) update records and \(K\) distinct pairs, this takes \(O(n+J+K\log K)\) time and \(O(n+K)\) space. The \(O(n)\) term initializes the tracked bits. The source can also keep the summaries for disjoint strata in the same pass by updating the affected stratum and the root.

We implemented the reducer against PostgreSQL logical decoding and a SQLite trigger journal. PostgreSQL uses an exported snapshot, a logical replication slot with full before images, and the \texttt{test\_decoding} output plug-in \cite{postgres}. SQLite records before and after values in a trigger journal with transaction revisions. The fixtures serialize the tracked writes and the fence markers within each source. Under that schedule, reducing the committed batches in journal order covers the read-visible flag states. A concurrent PostgreSQL primary can expose a different visibility order from the write-ahead log's commit order \cite{pgvisibility}. A deployment using such concurrent writes must establish the visibility condition in Section~\ref{sec:visibility} for its read semantics.

For the two-fence tests, both PostgreSQL markers are decoded from the same logical stream starting at the registered anchor. SQLite assigns each marker a committed local revision. Each adapter reconstructs its left-fence state from the prefix and reduces the fenced states to count extrema. With registered group labels, the grouped reducer updates each affected counter on a write and tests its extrema after processing the transaction. This takes \(O(n+J)\) time. The fixtures pause writes across the reference reads and use those reads only for scoring.

The artifact provides two kinds of checkable transcripts. The full-group check applies \eqref{eq:sharp_interval} to every group interval. The selective check reconstructs the initial belief from the registered cached counts and source-wide receipts, then applies only the group intervals actually requested. The checker binds those replies to the same registration, decision, and source-local fences, and checks their group membership, uniqueness, and budget. It recomputes the count interval and verdict without the observation policy, unrequested replies, or reference reads. Both checks assume trusted metadata and faithful source summaries.

\section{Certificate Evaluation}
\label{sec:initial_experiments}
The evaluation addresses three questions. First, do the checked bounds contain the true count in small, independently enumerated instances? Second, do joint summaries resolve more decisions than simpler summaries when a current cross-source join is unavailable? Third, how often does the evidence itself allow both verdicts near a threshold?

\subsection{Conformance and journal validation}
The small-instance checker enumerates complete Boolean matrices for a common three-source roster. It retains a candidate when its independently computed root and stratum change pairs occur in the corresponding emitted point sets. Across 80 fixtures it enumerated 10,271 compatible matrices. It checked 400 scoped certificates, including coefficients chosen independently of the optimizer. Every interval contained both exact extrema of the enumerated feasible worlds. This check covers a subset of the worlds in the convex relaxation. The soundness theorem covers the full relaxation. A separate comparison of 5,760 support evaluations confirmed that evaluating a linear form over the hull vertices reproduces its maximum over the underlying local points. The five-row construction was also checked by complete enumeration.

A native log test used 4,096 rows in each database. It applied 96 batches of twelve updates and an additional committed transaction that wrote and restored one bit. It also issued a rolled-back update. Both engines delivered 97 relevant committed transactions and 1,154 update records, with the rolled-back update absent. Both yielded the same 97 distinct directional points and the same ten hull vertices as a reference that recomputed the counts from full committed states. The transient in-transaction reversal left the change pair at \((0,0)\). This test establishes that the proposed evidence can be generated from those local journals. It measures implementation agreement under controlled data and writes.

\subsection{Independent reporting histories}
We replayed three independently served public reporting products for the contiguous United States \cite{noaa,epa,drought}. NOAA's nClimGrid-Daily provides county averages of daily maximum temperature. The EPA AirData archive supplies daily county air-quality index (AQI) records. The U.S. Drought Monitor, produced by a partnership that includes NOAA, supplies weekly county area statistics. These products have distinct publication pipelines and can reflect related environmental conditions. The analysis makes no assumption of statistical independence.

The roster contains 665 counties with complete records across the retained dates. EPA and Drought Monitor observations were matched by county code. In the NOAA county table we checked the postal state abbreviation, county code suffix, and normalized county name against the Census Bureau crosswalk before assigning a FIPS code \cite{census}. The registered flags were maximum temperature of at least \(30\,^\circ\mathrm{C}\), AQI of at least 51, and at least half of the county's area reported at drought category D1 or higher. The Drought Monitor flag is held over the record's indicated validity dates. The resulting benchmark contains 104 date states and 69,160 county-date observations per source. These flags define benchmark predicates over published records.

The replay uses all June through August 2023 dates as observation boundaries. For a reported age \(a\in\{1,3,7\}\) days, the first source's anchor is \(a\) days old, the second source's is \(\lceil a/2\rceil\) days old, and the third source's is one day old. Closing dates fall one, \(\lceil a/3\rceil\), and \(\lceil a/2\rceil\) days after the boundary, respectively. Each worker constructs evidence for one source and scope from that source's history. The verifier receives cached flags and later aggregate summaries. The evaluator uses the three aligned date states to score the true count. The archive dates and the replay schedule give observable changes under a controlled access contract. Exact live publication times and their delays are outside this replay.

We use two rules, requiring at least two of the three flags and requiring all three. The fixed decision thresholds are the ceilings of \(5\%\), \(10\%\), \(20\%\), \(30\%\), and \(40\%\) of the roster. A second stress test targets the cached count and its two immediate neighbors within the valid threshold range. The thresholds depend only on the roster or the anchors. The 276 windows produce 4,414 scenarios, of which 2,760 use fixed thresholds and 1,654 use thresholds close to the cached count. Nearby dates and repeated thresholds share data, so we report counts and paired differences for this replay.

\subsection{Comparators and access conditions}
The stale baseline thresholds the combined cached flags directly. The revision baseline issues a certified decision only if no projected flag changes anywhere in the bracketing windows. The marginal comparator uses the count ranges alone. The arithmetic comparator also uses directional maxima. For upward changes, it computes the minimum number of eligible rises needed to turn each previously false row into a match, then allocates the sum of the rise caps to the cheapest such changes. The complementary calculation uses falls. Intersecting those bounds with the marginal bound gives a sound interval for the monotone replay rules. Pooling caps across columns relaxes their allocation, so this inexpensive calculation can leave an avoidable ambiguity.

The first optimization comparator retains the count ranges and peak disagreements. A stronger directional comparator also retains the maximum rises and falls, all treated as separate limits. In \((U,D)\) coordinates this gives a polygon defined by the reported positive count interval, the peak of \(U+D\), bounds on \(U\) and \(D\), and the capacities determined by the anchor bits. Joint summaries use the hull of the observed points. For the stratified runs, we use the nine Census divisions as a fixed public partition and retain the whole-roster constraints \cite{divisions}. The regional directional comparator fits one certificate across the same scopes as the regional joint method. It retains the arithmetic and unpartitioned bounds when those are tighter. All of the comparisons begin with the same cached flags.

The primary access contract allows aggregate replies and withholds aligned row refreshes. We also retain a separate procurement replay where such refreshes are allowed. That replay measures the trade-off when a point-in-time read is available.

\section{Results}
The replay captures a measurable advantage from combining public strata with joint summaries. It also identifies two settings in which that advantage is small or unavailable.

\subsection{Coverage with aggregate-only access}
Table~\ref{tab:coverage} reports correct and wrong verdicts on all scenarios. All 276 windows have some change in at least one source. The revision check therefore declines every decision. The stale baseline issues 1,127 wrong verdicts. These errors measure the consequence of treating the asynchronous cached flags as a valid observation at the decision boundary.

\begin{table}[!t]
 \centering
 \caption{Decision outcomes in the county replay. The 2,760 fixed-threshold and 1,654 near-anchor scenarios total 4,414.}
 \label{tab:coverage}
 \setlength{\tabcolsep}{4pt}
 \begin{tabular}{@{}lrrr@{}}
 \hline
 Method & Correct & Deferred & Wrong\\
 \hline
 Cached verdict & 3,287 & 0 & 1,127\\
 Matching revisions & 0 & 4,414 & 0\\
 Marginal counts & 591 & 3,823 & 0\\
 Arithmetic change bounds & 691 & 3,723 & 0\\
 Count range and peak & 691 & 3,723 & 0\\
 Directional extrema & 765 & 3,649 & 0\\
 Joint summary & 784 & 3,630 & 0\\
 \hline
 Regional arithmetic & 951 & 3,463 & 0\\
 Regional directional extrema & 1,029 & 3,385 & 0\\
 Regional joint summaries & \textbf{1,056} & 3,358 & 0\\
 \hline
 \end{tabular}
\end{table}

Among the fixed thresholds, the whole-roster joint method resolves \(28.4\%\), and regional joint summaries resolve \(38.3\%\). Using the same regions, directional extrema resolve \(37.3\%\) and arithmetic bounds resolve \(34.5\%\). Joint summaries therefore account for 27 additional decisions relative to the matched regional directional method, a gain of just under one percentage point. Relative to the unpartitioned joint method, regional evidence adds 272 decisions. All issued decisions agree with the aligned reference.

\begin{figure}[!t]
 \centering
 \includegraphics[width=\columnwidth]{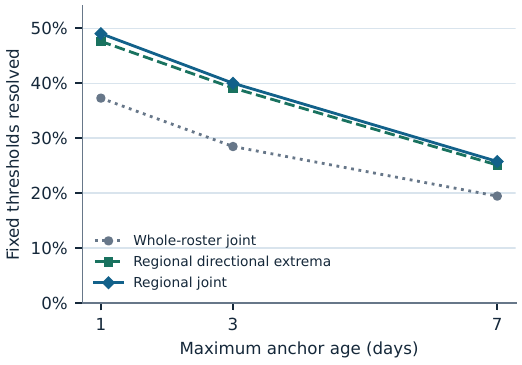}
 \caption{Fixed-threshold coverage by maximum cached-read age. Each age uses 920 scenarios. The two regional approaches share the same geographic partition.}
 \label{fig:coverage}
\end{figure}

Figure~\ref{fig:coverage} compares the methods at each maximum anchor age. The fixed-threshold coverage of regional joint summaries is \(49.0\%\) at one day, \(40.0\%\) at three days, and \(25.8\%\) at seven days. A June 5 replay illustrates the difference. At one-day maximum age, the rule requiring at least two flags has a threshold of 67 and a reference count of 199. With regional directional extrema the upper and lower bounds straddle 67. With regional joint summaries the checked bounds are \([74,413]\), which suffice to certify the decision.

\subsection{Response size and the one-round alternative}
Table~\ref{tab:bytes} reports median compact JSON response sizes per decision window under the three-source replay. The sums include body metadata and exclude transport headers and initial cached flags. The hull had a median of three vertices and a maximum of seven across unpartitioned source windows. With this short history and serialization, joint summaries used fewer bytes than directional extrema, which send separately named limits. A binary encoding or a much longer history could change the ordering.

\begin{table}[!t]
 \centering
 \caption{Median response bytes per replay window. Regional variants include the whole roster and nine division summaries.}
 \label{tab:bytes}
 \setlength{\tabcolsep}{6pt}
 \begin{tabular}{@{}lrr@{}}
 \hline
 Evidence & Whole roster & Regional\\
 \hline
 Count range and peak & 466 & \textemdash\\
 Directional extrema & 575 & 5,598\\
 Joint summaries & 484.5 & 4,625\\
 \hline
 \end{tabular}
\end{table}

Quoting the two support values for the multipliers already chosen by the whole-roster directional solver produced the same 765 decisions as that solver. Reoptimizing on the whole-roster joint shapes yields the 784 in Table~\ref{tab:coverage}. This finding limits the value of a one-round quote with those coefficients. Full summaries allow the client to choose new multipliers. An operational comparison would also account for queueing, round trips, and local log processing.

\subsection{Ambiguity under anchor-inclusive evidence}
In the anchor-inclusive replay, all sound methods deferred on the 1,654 thresholds near the cached count. To check whether these deferrals reflected the information in the summaries, we sampled days 7, 17, and 27 of each month, with all three maximum ages and both rules. The sample covers 54 window--rule pairs and 162 unresolved decisions. For each pair, an integer program searches for complete candidate states that match the cached row-group sizes and satisfy every reported whole-roster and regional hull. We independently checked the group counts and polygon membership of each returned completion using integers.

Two candidate states consistent with all released summaries had opposite verdicts in every sampled scenario. This is a sufficient ambiguity witness for the released-summary model. Establishing feasibility on both sides of the threshold suffices regardless of the solver's objective gap. A more informative interface could resolve those scenarios by eliminating at least one compatible completion through an authorized additional statistic or a narrower certified window. The ambiguity claim is conditional on the visible hull constraints, which permit states beyond actual date-specific histories.

\subsection{When exact point deltas are available}
We ran a separate comparison using BPI Challenge 2019, an anonymized purchase-to-pay log \cite{bpi}. The replay used 223,019 three-way matching line items, with separate projections for goods receipt and invoice receipt events. Both views derive from one original log. The rules count items with both positive net occurrences, and items with a positive invoice occurrence count and a nonpositive goods occurrence count. For each rule and cohort of size \(n\), we add offsets of \(0,\ \pm 1,\ \pm \max(2,\lceil n/100\rceil)\) to the cached count. We retain thresholds in \([1,n]\). The offsets of at most one item form the near-anchor subset.

The count-and-change certificate and the corresponding simple arithmetic bound settled the same 401 of 2,021 scenarios. A refresh using only the IDs whose bits differed at a common historical boundary resolved all 2,021. Starting with aggregate summaries and requesting those point deltas on unresolved trials used 13,516,645 response bytes, versus 12,673,693 for requesting point deltas directly, a \(6.7\%\) increase. The result favors exact deltas when both sources can answer at the required historical boundary and the client may receive updated identifiers.

\section{Evaluation of Two-Sided Fencing}
\label{sec:fences}
The preceding comparisons retain the original anchor in the possible state set. We now separate the effects of narrowing the observation window and changing which entities are grouped.

\subsection{Matched windows and group plans}
In the county replay, the narrowed intervals cover the day before the declared date through the day after it. The replay retains the original anchors, thresholds, and reference states. With a one-day cached read, the left fence can coincide with that read. The geography comparator uses the same nine Census divisions as before. We compare both direct count intervals and joint hulls over the whole roster and those divisions. The anchor-conditioned plan keeps up to eight groups based on cached patterns. Groups smaller than 20 rows are pooled. The roster and the grouping are fixed before examining current states.

The procurement replay retains the original 220 cut windows and their cached ages and thresholds. The goods interval extends from 15 minutes before to 20 minutes after the cut. The invoice interval extends from 20 minutes before to 15 minutes after the cut. Both are reconstructed from the original events by the source adapters. A balanced index partition and the anchor partition use the same number of groups, at most four. The whole-roster hull baseline uses the same fenced intervals and its own optimized certificate. The invoice-without-goods rule is evaluated by complementing the goods column. The hull baselines can retain their earlier aggregate bounds. We also measure the grouped certificate using only fenced counts.

Both schedules are controlled replay conditions. They use daily records or event timestamps to locate the available versions; they do not represent captured network timing or evidence that the upstream agencies expose the new protocol. Each comparison shares the same replayed cut, and every decision is checked against the original reference value.

\subsection{Resolution and correction of stale decisions}
Table~\ref{tab:fenced} reports the correctly resolved decisions and the subset that the verifier certified against the cached verdict. It includes both threshold families for county records and all cached-count offsets for procurement. Every issued verdict in the comparison agrees with the reference.

\begin{table}[!t]
 \centering
 \caption{Correct decisions with different fence and grouping contracts. A correction certifies the opposite of an incorrect cached verdict.}
 \label{tab:fenced}
 \setlength{\tabcolsep}{4pt}
 \begin{tabular}{@{}lrr@{}}
 \hline
 Evidence & Resolved & Corrections\\
 \hline
 \multicolumn{3}{@{}l}{County records (4,414 scenarios)}\\
 Original regional hull & 1,056 & 0\\
 Anchor groups, original windows & 1,421 & 0\\
 Regional hull, two-sided fences & 1,296 & 22\\
Anchor groups, two-sided fences & \textbf{1,749} & \textbf{83}\\
 \hline
 \multicolumn{3}{@{}l}{Procurement events (2,021 scenarios)}\\
 Original whole-roster certificate & 401 & 0\\
 Anchor groups, original windows & 864 & 0\\
 Balanced groups, two-sided fences & 420 & 0\\
 Whole-roster hull, two-sided fences & 791 & 0\\
 Anchor groups, two-sided fences & \textbf{1,695} & \textbf{454}\\
 \hline
 \end{tabular}
\end{table}

With matched two-sided windows, the count-only anchor partition resolves 1,749 county scenarios versus 1,296 with the regional optimization baseline. The gain includes 131 versus 37 resolutions on the 1,654 near-anchor trials. Retaining the original regional interval adds two decisions. Retaining the fenced regional interval as well raises coverage to 1,766, including 139 near-anchor trials. Anchor grouping in the original county windows resolves more fixed-threshold cases and certifies zero reversals, as predicted by Theorem~\ref{thm:anchorlimit}.

\begin{figure}[!t]
 \centering
 \includegraphics[width=\columnwidth]{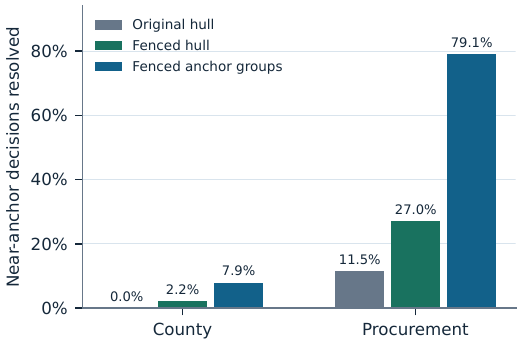}
 \caption{Percentage of near-anchor decisions correctly resolved. The matched-fence hull uses Census divisions for county records and the whole roster for procurement.}
 \label{fig:fencedcoverage}
\end{figure}

In procurement, using the same fences with whole-roster hulls resolves 791 scenarios, including 357 of the 1,320 near-anchor cases. Fenced anchor groups resolve 1,695 overall and 1,044 near the anchor. The method certifies corrections in 454 of the 634 stale errors, including 349 near-anchor errors. The balanced groups contain a similar mix of changes across cached signatures and make no certified corrections in this replay. Figure~\ref{fig:fencedcoverage} shows the effect of the two improvements at thresholds close to the cached count. Differences between the county and procurement results reflect their workloads and window widths. The fractions are descriptive and do not estimate independent decision probabilities.

\subsection{Verification and evidence cost}
An independent enumeration of 5,050 complete Boolean matrices covers up to four sources and three rows. It confirms 1,776 fixed-margin bounds and 4,038 interval-margin bounds against exact extrema. In the first two-engine fixture, the source totals within the fences range from 42 to 44 on a 64-row roster. The cached conjunction count is zero. The fenced count interval is \([20,44]\) and the anchor-inclusive interval is \([0,44]\). The selective transcript certifies the threshold of 20 using only the source-wide receipts. The reference count is 28.

In the second fixture the cached flags define two groups of 32. With two-sided fences and whole-roster summaries, the conjunction count is initially in \([0,9]\). The policy requests the PostgreSQL count interval for the group with all SQLite flags true at the anchor. An in-process adapter returns just the requested interval from the journal reduction. The selective checker uses that single interval to certify \([8,9]\), settling the threshold of eight. The reference count is nine. Regression tests exercise inconsistent counts, mismatched fence and registration fields, incomplete receipts, out-of-scope groups, duplicate requests, and budgets exceeded by the supplied transcript.

The bounded responses are small, but provisioning the anchor partition has a separate cost. In the recorded compact representation, median grouped count-array bodies total 198 bytes per county window and 104 bytes per procurement window. The equivalent count-array numbers for the matched geographic and balanced partitions are 239 and 120 bytes. These figures exclude transport and receipt headers. Transmitting one binary label byte per roster entry per source adds 1,995 bytes for a county registration and a median 39,842 bytes for procurement. A deployment can reuse that registration when its anchor and roster remain valid, or compress the labels explicitly. Any end-to-end cost comparison must account for registration, the additional fence exchange, and whether row-level point deltas are permitted.

\section{Deployment and Limits}
A connector deployment needs reliable entity identity, predictable history retention, and enough aggregate information relative to the thresholds users actually ask. The method lets the application apply the same rule when sources update on different schedules.

An application registers a cached read and an authorized group plan, waits for the left fences, marks the desired boundary, and requests right fences with source-wide summaries. A connector can satisfy the visibility contract by serializing the tracked writes with the markers. A connector that permits concurrent writes must cover every flag state that its read semantics allow at the cut. The agent can request additional group intervals for the same decision through read-only tools. The verifier records the resulting interval, boundary, and verdict. Missing history or a changed registration prevents certification. An application that uses the verdict to commit a write needs a predicate check or hold covering the write boundary.

Aggregate responses limit the row-level payload after the anchor. Registering row-to-group labels exposes a function of the cached flags to the connectors, and repeated or narrowly scoped requests can reveal membership. Deployment requires a suitable authorization policy and authenticated receipts from trusted sources. Soundness is conditional on the observations reported by those sources.

The county replay considers one season, complete-reporting counties, and two Boolean cardinality rules. Procurement uses two projections of one process log. Both replays use controlled observation windows and thresholds. The agent tasks operate on registered predicates rather than instructions interpreted from natural language. The measured savings concern requested statistics. Live publication timing, connector queueing, alignment of longer histories, and agent performance with natural-language goals remain open for evaluation.

\section{Related Work}
Sensing under partial observability and distributed query monitoring address complementary aspects of the problem. The agent plans what to observe. Each accepted source reply must also justify the update to its belief about a distinct decision boundary.

\subsection{Conditional planning and observation choice}
Bonet and Geffner formulate planning with sensing as search over belief states \cite{bonet}. Adaptive submodularity gives conditions under which greedy acquisition approximates the optimal expected reward \cite{adaptive}. In stochastic Boolean function evaluation, Deshpande, Hellerstein, and Kletenik study costly individual bit tests under a probability model, including linear threshold formulas \cite{sbfe}. Our observations return aggregate intervals over groups of matched rows. With a hard request budget, separable group bounds and a finite-population tail sum give a deterministic stopping criterion that needs no distribution over future replies.

\subsection{Snapshots, incomplete data, and monitoring}
Chandy and Lamport record a consistent distributed state from process and channel states \cite{chandy}. Atomic snapshot algorithms return a coherent cut through concurrent shared-memory updates \cite{afek}. RAMP transactions give atomic visibility to related writes in a database \cite{ramp}. Our goal is a threshold result under observations that bracket a boundary. The interface provides independently generated summaries of possible local states, and the certificate can settle the threshold while the full joined count remains uncertain.

Certain-answer semantics and completeness analysis reason over all databases represented by partial observations \cite{libkin,razniewski}. Classical event-atom methods bound a Boolean event from constraints on distributions over assignments \cite{hailperin}. Our scoped certificate applies a related construction to a fixed cached roster and independently fenced change histories. Geometric monitoring reduces communication by testing locally maintained regions of a global function \cite{geometric,safezones}. Shape-sensitive and compositional efforts improve those regions \cite{shapes,composable}. Here, the same question about a matched-entity count is asked at one declared cut. The planner reasons about aggregate replies that would refine the certificate at that cut.

\subsection{Decision validation in agent systems}
ToolSandbox and \(\tau^2\)-Bench evaluate agents in stateful tool environments \cite{toolsandbox,tautwo}. Their task designs expose dependencies between actions and observations. ShiftGuard evaluates precise commit-time predicates under infrastructure state races \cite{stale}. Our task is a decision at a declared cut when a tool cannot evaluate the joined predicate directly and discloses local aggregates. The benchmark isolates evidence acquisition under this contract using a scripted planner and a factual scorer. Its results concern that planning component.

\section{Conclusion}
A tool-using agent can plan against the conditions of a proof when it sees different versions of separate systems. Two-sided fences and groups defined by cached flags allow it to certify some corrections to stale decisions using aggregate replies. The reachability check stops when the remaining budget cannot yield a certificate under optimistic refinements. It preserved the greedy agent's decisions in both replays, with the largest additional budget-specific savings in county records. Many near-threshold county decisions remained open even with every allowed group reply. Those cases require stronger observations for the verifier to settle the threshold.

\section*{Preparation and Reproducibility}
The source distribution includes the planner, replay fixtures, checkers, database tests, and figures, with input provenance and complete decision outcomes. The reachability dynamic program and verdict checker use integer arithmetic. Observation ordering uses gain ratios and forecasts. The general Boolean certificate uses SciPy to find witnesses that can be checked independently. Generative AI tools assisted with literature discovery and experimental code. The authors retain responsibility for the work.

\end{document}